\documentclass{article}

\usepackage[T1]{fontenc}
\PassOptionsToPackage{numbers,sort&compress}{natbib}
\usepackage[preprint]{neurips_2026}
\usepackage{microtype}
\usepackage{graphicx}
\usepackage{booktabs}
\usepackage{placeins}
\usepackage{xcolor}
\usepackage{xurl}
\usepackage{amsmath,amssymb,mathtools,amsthm}
\definecolor{linkblue}{RGB}{20,65,140}
\usepackage[colorlinks=true,linkcolor=linkblue,citecolor=linkblue,urlcolor=linkblue]{hyperref}

\newtheorem{proposition}{Proposition}

\newcommand{\R}{\mathbb{R}}

\newcommand{\LSE}{\operatorname{LSE}}
\newcommand{\softmax}{\operatorname{softmax}}
\newcommand{\logsoftmax}{\operatorname{log\_softmax}}

\newcommand{\logonep}{\operatorname{log1p}}
\newcommand{\expmone}{\operatorname{expm1}}
\newcommand{\KL}{\mathrm{KL}}
\newcommand{\BFsixteen}{\mathrm{BF16}}
\newcommand{\FPsixteen}{\mathrm{FP16}}
\newcommand{\FPthirtytwo}{\mathrm{FP32}}
\newcommand{\FPsixtyfour}{\mathrm{FP64}}

\makeatletter
\def\bstctlcite{\@ifnextchar[{\@bstctlcite}{\@bstctlcite[@auxout]}}
\def\@bstctlcite[#1]#2{\@bsphack
  \@for\@citeb:=#2\do{%
    \edef\@citeb{\expandafter\@firstofone\@citeb}
    \if@filesw\immediate\write\csname #1\endcsname{\string\citation{\@citeb}}\fi}
  \@esphack}
\makeatother

\title{Practical Implications of Softmax and Cross-Entropy Numerical Issues}

\author{%
  Chang Sun\thanks{Equal contribution.} \qquad Haiyang Wang\footnotemark[1] \\
  California Institute of Technology \\
  \texttt{\{chsun, haiyangw\}@caltech.edu} \\
}

\begin{document}
\bstctlcite{IEEEexample:BSTcontrol}

\maketitle

\begin{abstract}
  Barron et al.~\cite{barron2026fix} identify two floating-point defects in common (log) softmax and cross-entropy implementations, in which hard-target gradients round to zero above a precision-dependent logit-margin cliff, and separate evaluation of student and teacher softmax probabilities cancels when their logits nearly coincide.
Across controlled diagnostics and language-model validations up to 8B parameters, we find that output-loss fixes improve training outcomes if, and likely only if, four conditions hold simultaneously: (C1) shifted log-sum-exp normalizers round to unity within half a ULP of the reduction accumulator, or student and teacher logits coincide within one ULP. (C2) no mechanism contributes order-of-one gradients mask ULP-level loss residuals presents, such as the existence of unmemorized examples, dropout, or label smoothing. (C3) adaptive optimizers amplify those residuals along flat or training-Fisher-nullspace directions unconstrained by weight decay. (C4) targets follow a deterministic, noise-free rule shared by training and test inputs, where infinite margins are optimal. Conditions (C1)-(C3) determine whether optimization trajectories change beyond hardware nondeterminism, and (C4) determines whether the resulting change is beneficial. As practical pretraining, finetuning, distillation, and preference-optimization pipelines violate (C1)-(C3), optimizer updates and held-out metrics usually change only within hardware nondeterminism. On the other hand, extending backward zero-sum conservation from the output loss to streamed tiled attention kernels removes systematic query and key gradient bias, a potentially useful kernel application for the proposed softmax fixes.

\end{abstract}

\section{Introduction}\label{sec:intro}

\subsection{Softmax Rounding Defects and Claimed Effects}\label{sec:defects}

Categorical cross-entropy maps logits $z \in \R^V$ and a target class $y \in \{1,\dots,V\}$ to $\ell(z, y) = -\logsoftmax_y(z) = \LSE(z) - z_y$ with $\LSE(z) = \ln \sum_{k=1}^V e^{z_k}$.
With exact arithmetic and Kronecker delta $\delta_{ky}$ ($\delta_{ky} = 1$ for $k = y$ and $0$ otherwise), the logit gradient $g_k = \partial \ell / \partial z_k$ has
\begin{equation*}
      g_k = \exp\bigl(z_k - \LSE(z)\bigr) - \delta_{ky}, \qquad |g_y| = (1 + e^{m_y})^{-1}, \qquad m_y := z_y - \ln \sum_{j=1}^V (1 - \delta_{jy}) e^{z_j}.
\end{equation*}
The gradient sums to zero across the vocabulary and pulls the target coordinate upward according to the target logit margin $m_y$.
In binary floating-point formats with $p$ significand bits, unity has unit-in-the-last-place spacing $\operatorname{ulp}(1) = 2^{-(p-1)}$. Max-shifted evaluation of $1 + e^{-m_y}$ rounds to unity once $e^{-m_y} \le \frac{1}{2}\operatorname{ulp}(1) = 2^{-p}$, or $m_y \ge c_p := p\ln 2$, which is $\sim 5.5$ for $\BFsixteen$ and $16.6$ for $\FPthirtytwo$ \cite{ieee2019standard,blanchard2021accurately}. The exact derivation is shown in Proposition~\ref{prop:app-cliff} in Appendix~\ref{app:theory}.

Above $c_p$, standard implementations round $\logsoftmax_y(z)$ and the target gradient $g_y$ to zero while non-target gradients $g_{j \neq y} > 0$ persist until exponent underflow, breaking zero-sum symmetry \cite{prieto2025grokking,liu2026grokking,barron2026fix}.
Barron et al.~\cite{barron2026fix} term this defect \emph{Softmax Collapse} and eliminate it by excluding $y$ from the log-sum-exp reduction via $\logonep$ and $\expmone$ and assigning $g_y = -\sum_{j=1}^V (1 - \delta_{jy}) g_j$ \cite{maaz2026property}.

A second defect arises in knowledge distillation and soft-target cross-entropy $-\sum_{k=1}^V p_k \logsoftmax_k(z_S)$ between teacher logits $z_T \in \R^V$ and student logits $z_S \in \R^V$ \cite{hinton2015distilling}, where the exact student gradient is $g = q - p$ for $p = \softmax(z_T)$ and $q = \softmax(z_S)$.
Evaluating $p$ and $\logsoftmax(z_S)$ through separate shift-and-normalize passes rounds them independently and leaves spurious gradients of order unit roundoff at $z_S = z_T$. Near $z_S = z_T$, subtractive cancellation in $q - p$ produces large relative error at a $1$-ULP logit gap, as shown in Figure~\ref{fig:c1-regimes}b \cite{higham2002accuracy,barron2026fix}.

Barron et al.~\cite{barron2026fix} term this defect \emph{Softmax Cancellation} and resolve it by evaluating $q - p$ from $\delta = z_S - z_T$ in log space via $\expmone$ and $\logonep$, yielding exact $g = 0$ at $z_S = z_T$.

Barron et al.~\cite{barron2026fix} attribute five training pathologies to these two rounding defects and report that their corrected loss functions resolve all five: (1) Cyclic slingshot loss spikes under adaptive optimizers \cite{thilak2022slingshot,prieto2025grokking,liu2026grokking}. (2) Slow grokking under weight decay \cite{power2022grokking,nanda2023progress,varma2023explaining,doshi2024grokking}. (3) Post-memorization accuracy collapse without weight decay. (4) Student drift away from teachers during distillation. (5) Obscured AdamW stationary margins $m^*(\epsilon) \approx \ln(1/\epsilon)$.

Because cross-entropy and $\KL$ divergence terminate nearly all classification, pretraining, supervised finetuning (SFT), and distillation pipelines, determining when these rounding defects alter realistic optimization is essential before modifying standard loss kernels.

\subsection{Practical Impact}\label{sec:scope}

We study the practical implications of applying these algebraic fixes to standard softmax cross-entropy and $\KL$ divergence across training and post-training pipelines.
Our mechanism-level diagnostics and model-scale runs show that algebraic output-loss fixes improve training outcomes if, and likely only if, Conditions~(C1)-(C4) hold simultaneously. Conditions~(C1)-(C3) determine whether optimization trajectories change beyond hardware nondeterminism, while Condition~(C4) determines whether any resulting change improves held-out performance.

\begin{itemize}
      \item[(C1)] Let $p_{\mathrm{acc}}$ denote the significand bit width of the registers accumulating the log-sum-exp reduction ($p_{\mathrm{acc}} = 24$ on $\FPthirtytwo$-accumulating GPU kernels, and $p_{\mathrm{acc}} = 8$ only in unpromoted per-operator $\BFsixteen$). For hard targets, shifted normalizers $1 + e^{-m_y}$ round to unity once $e^{-m_y} \le \frac{1}{2}\operatorname{ulp}_{\mathrm{acc}}(1) = 2^{-p_{\mathrm{acc}}}$, or $m_y \ge c_{\mathrm{acc}} := p_{\mathrm{acc}}\ln 2$ ($24\ln 2 \approx 16.6$ in $\FPthirtytwo$ and $8\ln 2 \approx 5.5$ in $\BFsixteen$). For soft targets, student and teacher logits must coincide within $1$~ULP ($z_S \approx z_T$).

      \item[(C2)] Nothing introduces $O(1)$ gradients into the minibatch that mask $O(2^{-p_{\mathrm{acc}}})$ output-loss rounding residuals. Nearly every batch token must enter the collapsed or sub-ULP regime simultaneously. Perturbations such as dropout masks, label smoothing, and even a small fraction of ambiguous or mislabeled examples prevent sub-ULP loss residuals from shifting the minibatch gradient.

      \item[(C3)] Adaptive preconditioning amplifies tiny residuals along unconstrained directions. Once active gradients vanish, Adam's second moment $\hat{v}_t$ falls to the rounding-residual scale. Whenever $\epsilon$ is smaller than that residual ($\ln(1/\epsilon) > c_{\mathrm{acc}}$ for hard-target collapse, satisfied at $\epsilon = 10^{-8}$ since $\ln 10^8 > 24\ln 2$), Adam takes $O(\eta)$ steps along directions unconstrained by weight decay $\lambda$. Held-out loss changes when those flat or training-Fisher-nullspace directions carry nonzero validation curvature ($\ker(F_{\mathrm{train}}) \not\subseteq \ker(F_{\mathrm{val}})$ \cite{sagun2018empirical,kunstner2019limitations}).

      \item[(C4)] Ground-truth targets follow a strictly deterministic, noise-free rule shared by training and test inputs. Driving $m_y$ past $c_{\mathrm{acc}}$ pushes predicted probabilities toward $\{0, 1\}$, matching the Bayes-optimal predictor on noiseless deterministic rules (such as clean modular arithmetic or exact teacher copies). Otherwise, pushing past the cliff overfits training-set artifacts whenever conditional entropy or sample noise is nonzero.

\end{itemize}

Section~\ref{sec:background} characterizes other numerical error sources in mixed-precision pipelines against which output-loss rounding acts.
Section~\ref{sec:mechanisms} isolates accumulator promotion, gradient mass loss under minibatch dilution, and Fisher-nullspace amplification versus implicit margin caps in controlled experiments.
Section~\ref{sec:llm} validates these mechanisms across same-checkpoint and post-training language-model distillation up to $8\text{B}$ parameters and end-to-end training runs across grokking, SFT, distillation, and preference optimization, where trajectories match within hardware nondeterminism across practical regimes.
Section~\ref{sec:attention} generalizes backward zero-sum conservation to streamed FlashAttention-2 kernels and evaluates its accuracy and runtime tradeoffs across standard and logit softcapped architectures.

\section{Other Numerical Error Sources}\label{sec:background}\label{sec:error-families}

Output-layer cross-entropy executes at the boundary between the (quantized) mixed-precision forward pass and backward pass \cite{micikevicius2018mixed,kalamkar2019study,higham2002accuracy}.
The algebraic rewrites of Barron et al.~\cite{barron2026fix} modify only the scalar reduction at the vocabulary head, recovering $O(2^{-p_{\mathrm{acc}}})$ target gradients above $c_{\mathrm{acc}} = p_{\mathrm{acc}}\ln 2$ and exact zeros at $z_S = z_T$, where $p_{\mathrm{acc}}$, $c_{\mathrm{acc}}$ are the number of significands and the collapse cliff in the accumulator and $z_S, z_T$ are student and teacher logits.
If surrounding operations inject larger orthogonal errors $\sigma_{\mathrm{upstream}} \gg \sigma_{\mathrm{loss}}$, eliminating $\sigma_{\mathrm{loss}}$ leaves the total parameter-gradient error ($\sigma^2_{\mathrm{total}} \approx \sigma^2_{\mathrm{upstream}} + \sigma^2_{\mathrm{loss}}$) unchanged.
In modern GPU pipelines, register promotion inside standard loss kernels already shrinks $\sigma_{\mathrm{loss}}$ itself to single-precision roundoff, while three surrounding sources of numerical error and regularization dominate the total gradient error.

Fused GPU online-softmax kernels act directly on $\sigma_{\mathrm{loss}}$ by decoupling reduction precision from logit storage precision.
The resulting collapse cliff $c_{\mathrm{acc}}$ is determined by $p_{\mathrm{acc}}$ of the registers accumulating the running maximum and exponential sum independently of the format of the logits.
PyTorch's CUDA \texttt{F.cross\_entropy} \cite{paszke2019pytorch}, TorchInductor's \texttt{online\_softmax\_reduce} under \texttt{torch.compile} \cite{milakov2018online,ansel2024pytorch}, and chunked Triton kernels such as Liger and Cut Cross-Entropy \cite{tillet2019triton,hsu2024liger,wijmans2025cut} upcast $\BFsixteen$ or $\FPsixteen$ logits into $\FPthirtytwo$ registers ($p_{\mathrm{acc}} = 24$) and downcast only at the output boundary. Such upcasts shrink $\operatorname{ulp}_{\mathrm{acc}}(1)$ to $2^{-23}$ and raises the active GPU cliff from $\sim 5.5$ to $\sim 16.6$ without altering the loss formula.
Since register promotion suppresses unfixed loss-reduction residuals $\sigma_{\mathrm{loss}}$ from $O(2^{-8})$ to $O(2^{-24})$ and pushes collapse beyond typical training margins, any remaining $\sigma_{\mathrm{loss}}$ sits four orders of magnitude below the $\BFsixteen$ rounding errors of surrounding layers and the kernel's own $\BFsixteen$ output cast.

In common mixed-precision training, pre-loss quantization and multi-layer backward rounding cascades introduce a gradient noise floor orders of magnitude above sub-cliff loss residuals.
Mixed-precision transformers compute hidden states $h \in \R^d$ and output projections $z = W h$ in $\BFsixteen$ (unit roundoff $u = 2^{-8}$) or $\FPsixteen$ ($u = 2^{-11}$), quantizing logits before the batch-mean loss $L = \frac{1}{N}\sum_{n=1}^N \ell(z_n, y_n)$ is evaluated.

In backpropagation, casting $\partial L / \partial z$ back to $\BFsixteen$ and multiplying through dozens of $\BFsixteen$ linear layers and attention blocks \cite{dao2022flashattention,dao2024flashattention2,shah2024flashattention3,dong2024flex} can flip rounding ties at each layer, introducing large relative parameter-gradient errors and amplifying $1$-ULP output-gradient perturbations across depth \cite{chen2026role}. Output-head loss modifications leave internal transformer rounding untouched, though Section~\ref{sec:attention} shows the proposed zero-sum conservation itself may generalize to streamed attention kernels' backward pass.

Post-training caches, adaptive denominators, and weight decay likewise bound late-stage updates outside the loss kernel.
Since floating-point spacing $\mathrm{ulp}(r)$ scales with the magnitude $|r|$, post-training objectives that cache and subtract sequence-summed log-probabilities across $L$ tokens (such as unnormalized DPO~\cite{rafailov2023direct} and sequence-level RL log-ratios) accumulate totals $|r| = O(L)$. For such objectives, a $\BFsixteen$ reference sum $r$ already enlarges its quantization step in proportion to $L$ (orders of magnitude on typical sequences) before subtracting policy and reference scores, which dominates per-token $\logsoftmax$ rounding.

On the other hand, in Adam(W)-like optimizers \cite{kingma2015adam,loshchilov2019decoupled}, $\hat{m}_t / (\sqrt{\hat{v}_t} + \epsilon)$ rescales vanishing gradients to $O(1)$ steps only until $|\hat{m}_t|$ or $\sqrt{\hat{v}_t} \lesssim \epsilon$ \cite{molybog2023theory,wortsman2024small}. With decoupled weight decay $\lambda > 0$, the bounded normalized step $|\hat{m}_t / (\sqrt{\hat{v}_t} + \epsilon)| \le 1$ is balanced by shrinkage $\lambda \theta$. It thus caps parameter norms at $O(1/\lambda)$ and usually prevents margin growth cross the $\FPthirtytwo$ cliff directly loss cliff regardless of $\epsilon$.
Even when $\lambda = 0$ and $\epsilon \ll 2^{-24}$ push margins far past the loss cliff, $\FPthirtytwo$ second-moment states $\hat{v}_t$ underflow $g_y^2 = e^{-2m_y}$ to zero around $m_y \approx 52$, imposing a downstream optimizer precision cliff still limits \texttt{corr-FP32} unless $\hat{v}_t$ is promoted to $\FPsixtyfour$, which standard mixed-precision pipelines do not do.

\section{Targeted Validation}\label{sec:mechanisms}

We isolate Conditions~(C1)-(C4) of Section~\ref{sec:scope} in controlled experiments before validating at language-model scale in Section~\ref{sec:llm}, with architectural and optimizer hyperparameters summarized in Appendix~\ref{app:setup}.
Throughout the rest of the work, \texttt{std-}$\tau$ and \texttt{corr-}$\tau$ denote standard max-shifted and target-excluded or $\expmone$-based cross-entropy evaluated in arithmetic precision $\tau \in \{\BFsixteen, \FPthirtytwo, \FPsixtyfour\}$, and $\tilde{g}$ denotes the computed floating-point logit gradient.

\subsection{Accumulator Promotion and Pre-Cliff Rounding}\label{sec:mech-accum}

\begin{table}[htbp]
    \caption{Empirical collapse cliff $c_{\mathrm{acc}}$ (margin $m_y$ at which $\tilde{g}_y$ first rounds to zero) on $\BFsixteen$ input logits at $V = 256{,}000$. Standard GPU implementations accumulate online reductions in $\FPthirtytwo$, placing $c_{\mathrm{acc}}$ at $15.4$-$16.0$.}

    \label{tab:kernel-cliffs}
    \centering
    \footnotesize
    \begin{tabular}{@{}llc@{}}
        \toprule
        Implementation ($\BFsixteen$ Input)                & Reduction Accumulator                         & Collapse Cliff $c_{\mathrm{acc}}$ \\
        \midrule
        Unpromoted \texttt{std-BF16}                       & $\BFsixteen$ ($p_{\mathrm{acc}} = 8$)         & $5.55$                            \\
        PyTorch CPU \texttt{F.cross\_entropy}              & $\BFsixteen$ ($p_{\mathrm{acc}} = 8$)         & $5.55$                            \\
        PyTorch CUDA \texttt{F.cross\_entropy}             & $\FPthirtytwo$ ($p_{\mathrm{acc}} = 24$)      & $15.99$                           \\
        Explicit \texttt{std-FP32} ($\FPthirtytwo$ upcast) & $\FPthirtytwo$ ($p_{\mathrm{acc}} = 24$)      & $15.74$                           \\
        \texttt{torch.compile} online softmax              & $\FPthirtytwo$ ($p_{\mathrm{acc}} = 24$)      & $15.49$                           \\
        Liger fused cross-entropy                          & $\FPthirtytwo$ ($p_{\mathrm{acc}} = 24$)      & $15.36$                           \\
        Corrected cross-entropy \cite{barron2026fix}       & $\BFsixteen$ or $\FPthirtytwo$ (target-excl.) & $>46$                             \\
        \bottomrule
    \end{tabular}
\end{table}

\begin{figure}[htbp]
    \centering
    \includegraphics[width=\textwidth]{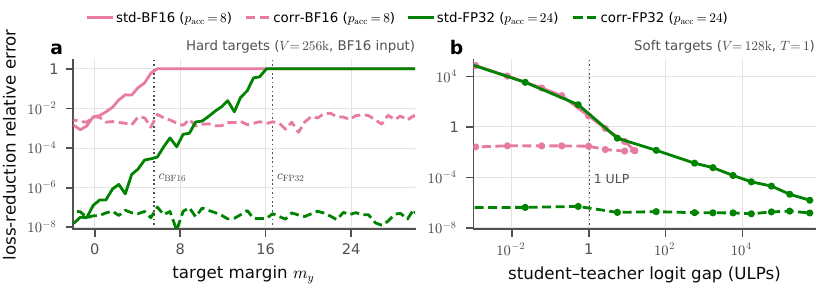}
    \caption{Condition~(C1) regime boundaries for pure loss-reduction error against the exact gradient of the loss inputs. \textbf{(a)} Hard-target error $|\tilde{g}_y - g_y|/|g_y|$ on fixed $\BFsixteen$ logits ($V = 256{,}000$) across margin $m_y$ alongside cliffs $c_{\BFsixteen}, c_{\FPthirtytwo}$. \textbf{(b)} Soft-target error $\|\tilde{g} - g\|_2 / \|g\|_2$ ($V = 128{,}256, T = 1$) across RMS student-teacher logit gap in ULPs.}
    \label{fig:c1-regimes}
\end{figure}

Condition~(C1) places the active failure boundary at accumulator precision $c_{\mathrm{acc}}$ instead of logit storage precision $c_p$, even though relative gradient error rises continuously before the cliff.
Table~\ref{tab:kernel-cliffs} and Figure~\ref{fig:c1-regimes} test both claims directly on $\BFsixteen$ inputs.

Table~\ref{tab:kernel-cliffs} shows that every standard GPU implementation promotes online reductions to $\FPthirtytwo$ ($p_{\mathrm{acc}} = 24$) and retains nonzero target gradients up to $c_{\mathrm{acc}} \in [15.4, 16.0]$\footnote{On may notice that they are slightly below the ideal $24\ln 2 \approx 16.6$ cliff. Likely mostly due to the logits term summation and some other rounding.}, whereas only unpromoted $\BFsixteen$ implementations collapse at $c_{\BFsixteen} = 5.55$.

Figure~\ref{fig:c1-regimes} also shows why rising pre-cliff relative error does not alter optimization.
Standard softmax rounding adds a constant $O(2^{-p_{\mathrm{acc}}})$ absolute error independent of true gradient magnitude, so relative error climbs smoothly as $|g_y| \approx e^{-m_y}$ in Figure~\ref{fig:c1-regimes}a or $\|q - p\|_2$ in Figure~\ref{fig:c1-regimes}b shrinks toward zero.
Below unity relative error ($m_y < c_{\mathrm{acc}}$ or $\|z_S - z_T\| > 1$~ULP), $\tilde{g}$ preserves its descent sign and nonzero scale, where stochastic gradient descent (SGD) sees an $O(2^{-p_{\mathrm{acc}}})$ perturbation, and Adam's ratio $\hat{m}_t / \sqrt{\hat{v}_t}$ cancels multiplicative scale error while keeping $\hat{v}_t > 0$.
Under such conditions, updates break only at collapse (relative error $\sim 1$), where $\tilde{g}_y$ goes to zero or sub-ULP noise overtakes $q - p$ and flips coordinate signs.

\subsection{Gradient Mass Loss Under Minibatch Dilution}\label{sec:mech-dilution}

Barron et al.~\cite{barron2026fix} attribute collapse-induced degradation to batches with a large share of high-margin tokens.
However, when a minibatch mixes collapsed tokens with unmemorized soft tokens, the soft tokens usually dominate the batch gradient since each collapsed token loses at most $|g_y| \le 2^{-p_{\mathrm{acc}}}$ of target gradient ($\le 6 \times 10^{-8}$ in $\FPthirtytwo$, $4 \times 10^{-3}$ in $\BFsixteen$), whereas each soft token contributes $|g_y| = O(1)$, typically $0.01$-$1$.
Hence, a large collapsed-token fraction $\phi < 1$ does not inherently imply a significant error in the cumulative gradient.
For a minibatch of $N$ tokens with logits $z_n \in \R^V$, targets $y_n \in \{1, \dots, V\}$, per-token cross-entropy losses $\ell_n := -\logsoftmax_{y_n}(z_n)$, exact logit gradients $g_n$, computed gradients $\tilde{g}_n$, and collapsed subset $\mathcal{C} := \{n : \tilde{g}_{n, y_n} = 0\}$ ($\phi = |\mathcal{C}| / N$). Each token's target-gradient magnitude and the batch \emph{gradient mass loss} satisfy
\begin{equation*}
    |g_{n, y_n}| = 1 - e^{-\ell_n}, \qquad \mu_{\mathrm{loss}} := \frac{\sum_{n \in \mathcal{C}} |g_{n, y_n}|}{\sum_{n=1}^N |g_{n, y_n}|} \;\lesssim\; \frac{\phi}{1 - \phi} \, 2^{-p_{\mathrm{acc}}}.
\end{equation*}
Proposition~\ref{prop:app-dilution} in Appendix~\ref{app:theory} derives the upper bound whenever uncollapsed soft tokens carry $|g_{n, y_n}| = \Theta(1)$.
For language models, since $|g_{n, y_n}| = 1 - e^{-\ell_n} \asymp \min(1, \ell_n)$, perplexity $\mathrm{PPL} = \exp\bigl(\frac{1}{N}\sum_{n=1}^N \ell_n\bigr)$ directly indicates if $\Theta(1)$ soft tokens are present. Batches with $\mathrm{PPL} > 1$ retain $\Theta(1)$ target-gradient pull and become dominated by memorized tokens only as $\ell_n \to 0$ and $\mathrm{PPL} \to 1$.

\begin{figure}[t]
    \centering
    \includegraphics[width=\textwidth]{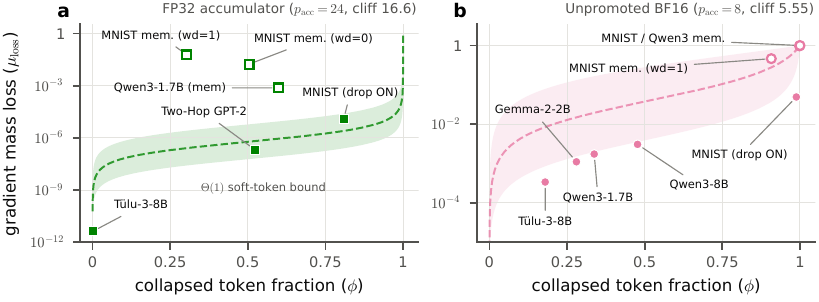}
    \caption{Gradient mass loss $\mu_{\mathrm{loss}}$ versus collapsed-token fraction $\phi$ under \textbf{(a)} $\FPthirtytwo$ accumulation ($p_{\mathrm{acc}} = 24$) and \textbf{(b)} unpromoted $\BFsixteen$ ($p_{\mathrm{acc}} = 8$). Shaded bands (dashed center) plot the worst-case cliff upper bound for uncollapsed mean $|g_{n, y_n}| \in [0.01, 1]$ ($0.1$). Filled markers retain $\Theta(1)$ soft tokens and open markers are memorized.}
    \label{fig:cliffs}
    \vspace{-0.5cm}
\end{figure}

Figure~\ref{fig:cliffs} compares empirical batches against that worst-case cliff bound, where the shaded band spans uncollapsed mean target differences in $[0.01, 1]$ (dashed curve at $0.1$) when every collapsed token loses the full $2^{-p_{\mathrm{acc}}}$ cliff maximum.
Whenever active $\Theta(1)$ tokens remain present (filled markers), runs lie inside or below the shaded band so $\sqrt{\hat{v}_t} \gg \epsilon$ prevents slingshot collapse \cite{thilak2022slingshot,prieto2025grokking,liu2026grokking}.
Only under dropout-free subset memorization (open markers), where uncollapsed margins also shrink toward the cliff and violate $|g_{n, y_n}| = \Theta(1)$, do $\FPthirtytwo$ runs rise above the band in Figure~\ref{fig:cliffs}a and unpromoted $\BFsixteen$ runs approach $\mu_{\mathrm{loss}} \approx 1$ as $\phi \to 1$ in Figure~\ref{fig:cliffs}b.

\begin{figure}[t]
    \centering
    \includegraphics[width=\textwidth]{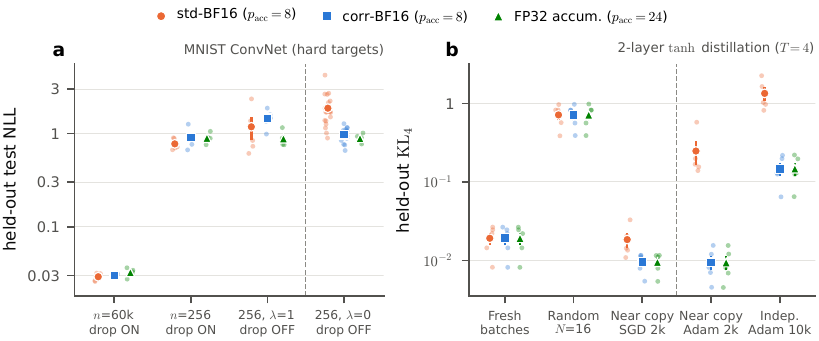}
    \caption{Empirical test of Condition~(C2) (dots: individual seeded runs, markers: means, bars: $\pm 1\,\mathrm{SEM}$). \textbf{(a)} MNIST ConvNet held-out NLL across dataset size, dropout, and weight decay $\lambda$. \textbf{(b)} Synthetic $2$-layer $\tanh$ distillation at temperature $T = 4$ held-out $\KL_4$ across batch reuse, student initialization, and optimizer.}
    \label{fig:c2-masking}
    \vspace{-0.5cm}
\end{figure}

To verify Condition~(C2) on end-to-end training cases, we design two controlled systems that systematically toggle active-gradient sources.
For hard-target classification, we train a $1.2\text{M}$-parameter convolutional network on MNIST \cite{lecun1998gradient} with Adam on either the full $60{,}000$-image dataset or a $256$-image memorization subset, toggling dropout and decoupled weight decay $\lambda \in \{0, 1\}$.
Whenever active examples, dropout masks, or strong weight decay are present, paired runs between standard and corrected cross-entropy match within paired seed variance to the left of the dashed line in Figure~\ref{fig:c2-masking}a.

Cliff-induced test-NLL drift appears only when both dropout and weight decay are disabled on the $256$-image subset in unpromoted \texttt{std-BF16}, as shown to the right of the dashed line in Figure~\ref{fig:c2-masking}a, and vanishes under standard $\FPthirtytwo$-accumulated automatic mixed precision.

For soft-target distillation, we train a $156$-parameter $2$-layer $\tanh$ student against a frozen teacher of the same architecture with temperature $T = 4$, varying batch reuse ($N = 16$ fixed inputs vs.\ fresh batches), student initialization (random vs.\ near-copy perturbation, plus an independently initialized student trained for $10\mathrm{k}$ steps on reused batches, \texttt{Indep.\ Adam 10k}), and optimizer (SGD vs.\ Adam).
Fresh batches or unconverged random initialization keep functional gradients active, and SGD limits nullspace drift to a small $O(\eta\|b_\perp\|)$ residual; by contrast, reused $N = 16$ batches under Adam inflate held-out $\KL_4$ in unpromoted \texttt{std-BF16} once $z_S \approx z_T$, while $\FPthirtytwo$ loss accumulation matches \texttt{corr-BF16} across every regime in Figure~\ref{fig:c2-masking}b.

\subsection{Nullspace Drift and Implicit Margin Caps}\label{sec:mech-optim}

We next isolate when sub-ULP rounding residuals accumulate across steps under Condition~(C3) and when resulting trajectory changes help or hurt generalization under Condition~(C4).
In soft-target distillation minimizing $T^2 \KL_T$ with $\KL_T := \KL(\softmax(z_T / T) \,\|\, \softmax(z_S / T))$ at temperature $T = 4$, initializing a student as an exact copy of its teacher ($z_S = z_T$) on small reused batches zeroes out functional gradients. Proposition~\ref{prop:app-soft-optim} in Appendix~\ref{app:theory} shows that Adam then normalizes $O(2^{-p_{\mathrm{acc}}})$ cancellation residuals into $O(\eta)$ steps along the rank-deficient training Fisher nullspace $\ker(F_{\mathrm{train}})$, inflating held-out divergence while SGD and corrected $\KL$ stay suppressed.

Such exact match rarely occurs in practice, and whenever student and teacher differ ($z_S \neq z_T$), functional gradients dominate and $\FPthirtytwo$ loss accumulation matches corrected cross-entropy, as shown in Figure~\ref{fig:c2-masking}b.

\begin{figure}[t]
    \centering
    \includegraphics[width=\textwidth]{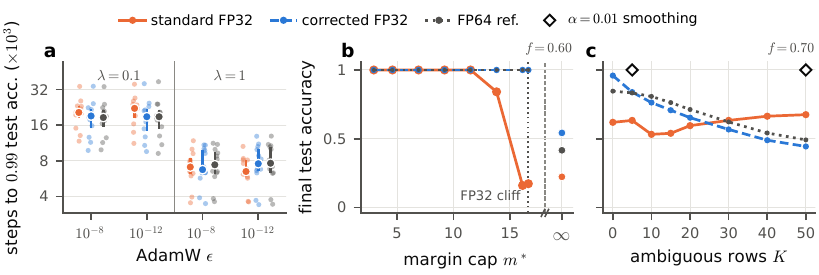}
    \caption{Grokking speed, margin caps, and ambiguous-row sign reversal on $a + b \bmod 113$. \textbf{(a)} Steps to reach $0.99$ test accuracy on a $1$-layer Transformer across weight decay $\lambda$ and AdamW $\epsilon$ (dots: seeds, bars: interquartile range, ringed circles: medians). \textbf{(b, c)} Final test accuracy on a $3$-layer MLP ($\lambda = 0, \epsilon = 10^{-25}$) versus soft-target margin cap $m^*$ at $f = 0.60$ (axis break before $\infty$) and appended uniform-target rows $K$ at $f = 0.70$ (open diamonds: $\alpha = 0.01$ smoothing).}
    \label{fig:grok-scope}
    \vspace{-0.5cm}
\end{figure}

For hard targets, we study algorithmic grokking on modular addition ($a + b \bmod 113$), training $1$-layer Transformers and $3$-layer ReLU MLPs with AdamW on a fraction $f \in (0, 1)$ of the $113^2$ input pairs \cite{power2022grokking,nanda2023progress,prieto2025grokking}.
With weight decay enabled on $1$-layer Transformers, as shown in Figure~\ref{fig:grok-scope}a, \texttt{corr-FP32} tracks \texttt{std-FP64} without consistently accelerating grokking over \texttt{std-FP32}: suppressing slingshot perturbations can instead delay escape from memorization.

As shown in Figure~\ref{fig:grok-scope}b, without weight decay ($\lambda = 0$), noiseless full-batch training drives every margin past $c_{\FPthirtytwo}$ and triggers cyclic slingshot collapses in \texttt{std-FP32}, whereas \texttt{corr-FP32} improves test accuracy on clean $3$-layer MLPs across full-batch and minibatch regimes whenever $\ln(1/\epsilon) > 24\ln 2$, satisfying Conditions~(C1)-(C4).

Condition~(C4) also breaks under target smoothing or data impurities, where the gain of corrected cross-entropy vanishes or reverses. Under soft targets $\tilde{y}_k = (1 - \alpha)\delta_{ky} + \alpha \nu_k$ with non-target mass $\alpha \in (0, 1)$ over the one-hot distribution, any $\alpha$ that keeps $m^* < c_{\FPthirtytwo}$ eliminates collapses and yields perfect test accuracy across all precision configurations, as shown in Figure~\ref{fig:grok-scope}b.
To simulate data impurities, we append $K$ duplicate training rows with uniform $1/V$ (informationless) targets, pinning those $K$ ambiguous inputs near zero margin. While \texttt{std-FP32} stops driving the remaining memorized rows once they reach $c_{\FPthirtytwo}$, \texttt{corr-FP32} continues pushing memorized-row margins far past $c_{\FPthirtytwo}$, distorting shared operand features and dropping test accuracy well below \texttt{std-FP32}. Adding soft labels ($\alpha = 0.01$) caps memorized margins and restores full accuracy under all precisions, as shown in Figure~\ref{fig:grok-scope}c, where the advantage of corrected cross-entropy vanishes and reverses once $K > 25$ out of the $113^2$ input pairs.

\section{Language-Model Validation}\label{sec:llm}

\subsection{Same Checkpoint Distillation}\label{sec:llm-audit}

Section~\ref{sec:mechanisms} showed that output-loss fixes alter optimization only when token margins cross $c_{\mathrm{acc}}$ or student and teacher logits coincide within $\sim 1$~ULP under Condition~(C1).
To test whether pretrained language models ever enter Conditions~(C1)-(C3) and if the proposed fix poses any measurable effects, we first evaluate four warm supervised checkpoints: Qwen3-1.7B-Base \cite{yang2025qwen3,henry2020query}, Gemma-2-2B-it \cite{gemmateam2024gemma}, Qwen3-8B-Base, and Llama-3.1-Tulu-3-8B-SFT \cite{lambert2024tulu}. We also include a Qwen3-1.7B control trained for $100$ steps to memorize a single conversational batch (Qwen3 mem.) that is forcefully pushed into the cliff regime through repeated exposure to the same target tokens.

For each checkpoint, we warm AdamW moment states on ground-truth response tokens from GSM8K \cite{cobbe2021training} for the Qwen3 and Gemma-2 models and from the T\"ulu-3 SFT mixture \cite{lambert2024tulu} for Llama-3.1-Tulu-3-8B-SFT, masking prompt tokens out of the loss. We then freeze parameters and optimizer moments inside the $\BFsixteen$ mixed-precision model and evaluate the relative cloned-AdamW step shift
\begin{equation*}
    R_t = \frac{\|U(G_{\mathrm{var}}) - U(G_{\mathrm{base}})\|_2}{\|U(G_{\mathrm{base}})\|_2},
\end{equation*}
where $U(G)$ denotes a single AdamW parameter update step computed from gradient $G$ starting at the shared frozen state.
To calibrate upstream mixed-precision noise, we construct two same-model baselines: Repeat run executes the identical \texttt{std-FP32} pass twice to measure CUDA FlashAttention backward nondeterminism. PyTorch vs.\ explicit \texttt{std-FP32} tests PyTorch CUDA \texttt{F.cross\_entropy} against explicit \texttt{std-FP32}, two implementations of the standard formula that share the $\FPthirtytwo$ cliff in Table~\ref{tab:kernel-cliffs} and differ only in $\FPthirtytwo$ reduction order before casting $\partial L/\partial z$ to $\BFsixteen$ for backpropagation.

\begin{figure}[t]
    \centering
    \includegraphics[width=\textwidth]{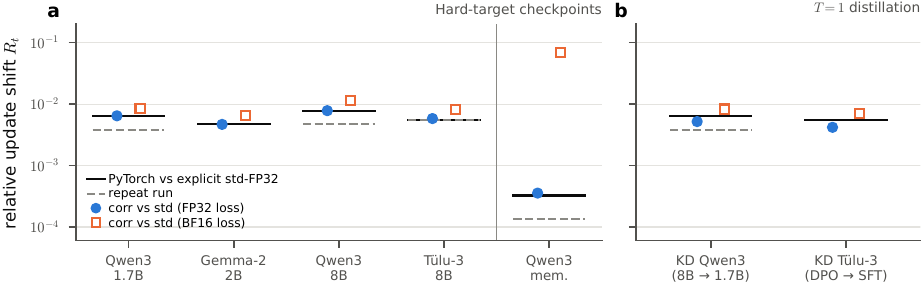}
    \caption{Drifts of one optimizer update step. \textbf{(a)} Cloned-AdamW step shift $R_t$ on hard-target checkpoints (Gemma-2 is deterministic, repeat has no drift under FlexAttention). \textbf{(b)} Cloned-AdamW step shift $R_t$ on $T = 1$ cross-size (KD Qwen3) and same-architecture (KD T\"ulu-3) distillation.}
    \label{fig:llm-val}
    \vspace{-0.5cm}
\end{figure}

According to the perplexity condition described in Section~\ref{sec:mech-dilution}, all four warm checkpoints stay in the $\Theta(1)$ soft-token regime on ground-truth dataset responses because batch perplexity $\mathrm{PPL}$ remains well above unity ($1.2$-$1.6$ on GSM8K and $\sim2.9$ on T\"ulu-3). Response tokens in common runs stay below $c_{\FPthirtytwo}$, where only the memorized Qwen3 mem.\ control collapses $\mathrm{PPL}$ to $\sim1 + 4 \times 10^{-6}$ and rises above the band in Figure~\ref{fig:cliffs}a. With pure $\BFsixteen$, the warm checkpoints still stay inside the soft-token band as shown in Figure~\ref{fig:cliffs}b.
For common $\BFsixteen$ transformer blocks, projection and FlashAttention rounding introduce whole-model parameter-gradient errors several orders of magnitude larger than the isolated output-loss difference in a deterministic $\FPthirtytwo$ model.
As shown in Figure~\ref{fig:llm-val}a, replacing \texttt{std-FP32} with \texttt{corr-FP32} changes the AdamW step no more than swapping PyTorch \texttt{F.cross\_entropy} to explicit \texttt{std-FP32}, including the memorized control, and single-step $\FPsixtyfour$ validation-loss changes remain inside repeat-run noise.

We then test whether knowledge distillation at temperature $T = 1$ approaches the sub-ULP Condition~(C1) regime ($z_S \approx z_T$) of exact self-distillation. We evaluate cross-size distillation from Qwen3-8B-Base to Qwen3-1.7B-Base (KD Qwen3) alongside same-architecture distillation from Llama-3.1-Tulu-3-8B-DPO into Llama-3.1-Tulu-3-8B-SFT (KD T\"ulu-3), where both checkpoints share the same initialization. As shown in Figure~\ref{fig:llm-val}b, logits in both pairs maintain finite divergence far above $1$~ULP across tokens and keep corrected $\KL_1$ on the $\BFsixteen$ reduction-order floor, where the proposed fix has no measurable impact.

\subsection{End-to-End Training and Post-Training}\label{sec:llm-e2e}

\begin{figure}[t]
    \centering
    \includegraphics[width=\textwidth]{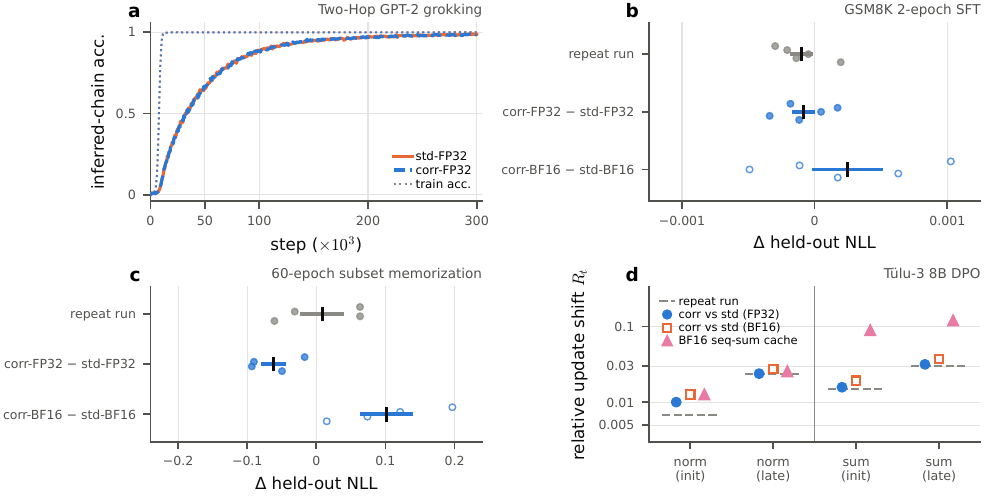}
    \caption{End-to-end training and post-training evaluations. \textbf{(a)} Two-Hop GPT-2 inferred-chain training (dotted) and test accuracy. \textbf{(b, c)} Paired-seed Qwen3-1.7B GSM8K held-out $\Delta\mathrm{NLL}$ (dots: individual runs, ticks: means, bars: $\pm 1\,\mathrm{SEM}$). \textbf{(d)} T\"ulu-3 $8\text{B}$ DPO cloned-AdamW step shift $R_t$ at SFT initialization (\texttt{init}) and converged DPO (\texttt{late}).}
    \label{fig:llm-e2e}
    \vspace{-0.5cm}
\end{figure}

For end-to-end training from scratch, we evaluate the two-hop knowledge-composition grokking benchmark proposed in Wang et al.~\cite{wang2024grokked}, training an $8$-layer GPT-2 model \cite{radford2019language} under $\FPsixteen$ automatic mixed precision with weight decay and dropout on synthetic relation chains $(e_1, r_1, r_2) \to (e_3, \texttt{</a>})$.
Here, \texttt{std-FP32} uses PyTorch CUDA \texttt{F.cross\_entropy} with typical $\FPthirtytwo$ logits upcast, compared against target-excluded \texttt{corr-FP32} loss.
As shown in Figure~\ref{fig:llm-e2e}a, both arms saturate training accuracy without slingshot collapses and follow matching test-accuracy trajectories across all $300\mathrm{k}$ steps, grokking cleanly to matching $\sim 0.99$ test accuracy and $\sim 1.00$ atomic accuracy.
Although deterministic \texttt{</a>} delimiter tokens cross $c_{\FPthirtytwo}$, target entity tokens $e_3$ stay below the cliff in both configs and keep gradient mass loss near single-precision roundoff, shown as Two-Hop GPT-2 in Figure~\ref{fig:cliffs}a.

For post-training supervised finetuning, we test if multi-step optimization would accumulate sub-cliff residuals on GSM8K response tokens \cite{cobbe2021training,sheng2025hybridflow}. We finetune Qwen3-1.7B-Base with \texttt{corr-FP32/BF16}, PyTorch CUDA \texttt{F.cross\_entropy} for \texttt{std-FP32/BF16}, and an independent \texttt{repeat run} that measures inherent trajectory variance under FP32.
Across five same seeds, each of two epoch SFT on the full training set, Figure~\ref{fig:llm-e2e}b shows that shifts for both \texttt{corr-FP32} vs \texttt{std-FP32} and \texttt{corr-BF16} vs \texttt{std-BF16} include zero in the one SEM band, and the FP32 spread is compatible with the repeat-run variance.
As in Figure~\ref{fig:cliffs}b, under unpromoted \texttt{std-BF16}, over half of response tokens round to zero target gradient. However, active soft tokens dominate the batch gradient and leave held-out metrics unchanged, still violating Condition~(C2).
Only under sixty-epoch memorization of a fixed $256$-problem subset, unpromoted \texttt{std-BF16} would collapse nearly the entire batch. On natural reasoning chains, this also violates Condition~(C4) and the $\BFsixteen$ cliff curbs overfitting and yields lower held-out NLL than \texttt{corr-BF16} in Figure~\ref{fig:llm-e2e}c. Under \texttt{std-FP32}, active tokens still dominate and the paired shift stays within $2\times$ the combined repeat run standard error.

For preference optimization, we compare per-token $\logsoftmax$ rounding against the sequence-sum quantization error of Section~\ref{sec:background} in DPO \cite{rafailov2023direct} on the T\"ulu-3 preference mixture \cite{lambert2024tulu}. We evaluate both DPO initialization at Llama-3.1-Tulu-3-8B-SFT (\texttt{init}, policy and frozen reference coincide) and converged Llama-3.1-Tulu-3-8B-DPO against its frozen SFT reference (\texttt{late}). Loss computed with both length normalized mean scores (\texttt{norm}) and unnormalized sequence sums (\texttt{sum}) are examed.
As shown in Figure~\ref{fig:llm-e2e}d, adopting \texttt{corr-FP32} or \texttt{corr-BF16} brings AdamW update shifts closer to the repeat-run floor in both \texttt{norm} and \texttt{sum}.
However, in both setting the induced shift increment is not larger than the repeat-run floor itself, which is expected to have limited practical implication. Also, common practice such as caching precomputed reference sequence sums in $\BFsixteen$ shifts \texttt{sum}-DPO updates several times above the repeat floor at both \texttt{init} and \texttt{late}, dominating per-token $\logsoftmax$ precision.

\section{Zero-Sum Conservation in Tiled Attention Backward}\label{sec:attention}

While the proposed fix to softmax has limited practical impact in standard mixed-precision pipelines, we find that its core conservation principle could be generalized to the flash attention implementation, and we extend softmax zero-sum conservation from the output loss to tiled self-attention \cite{dao2022flashattention,dao2024flashattention2,shah2024flashattention3,dong2024flex}, where finite-precision backward passes introduce systematic gradient bias \cite{golden2024flash,qiu2026why,chen2026broken}.
Forward target-excluded $\logonep$ \cite{barron2026fix} does not apply directly to FlashAttention as the attention weights $P_{ij} = \softmax(Q_i K_j^\top / \sqrt{d_h})$ for $Q_i, K_j, V_j \in \R^{d_h}$ carry no target index and a streaming pass cannot identify the row argmax before scanning all key tiles. Storing the rounded forward output $\tilde{O}_i$ casted from $\sum_j P_{ij} V_j$ in floating point also truncates sub-roundoff weights directly.
In the backward pass, given $dO_i = \partial L / \partial O_i$ and $dP_{ij} = \langle dO_i, V_j \rangle$, exact score gradients
\begin{equation*}
    D_{ij} = P_{ij}(dP_{ij} - \Delta_i), \qquad \Delta_i = \sum_k P_{ik} dP_{ik},
\end{equation*}
satisfy $\sum_j D_{ij} = 0$. Standard FlashAttention-2 breaks $\sum_j \tilde{D}_{ij} = 0$ in finite precision through two rounding sources: approximating $\tilde{\Delta}_i = \langle dO_i, \tilde{O}_i \rangle$ from the rounded output $\tilde{O}_i$ (while recomputing $\tilde{P}_{ij}$ from a rounded log-sum-exp), and rounding the score-gradient terms $\tilde{D}_{ij}$ before the $dQ$ and $dK$ matrix multiplies. The resulting residual $\rho_i = \sum_j \tilde{D}_{ij}$ injects a rank-one bias $(\rho_i / \sqrt{d_h})\bar{K}_i$ along $\bar{K}_i = \sum_j P_{ij} K_j$ into $dQ_i$ and leaks symmetrically into $dK_j$.

\begin{figure}[t]
    \centering
    \includegraphics[width=\textwidth]{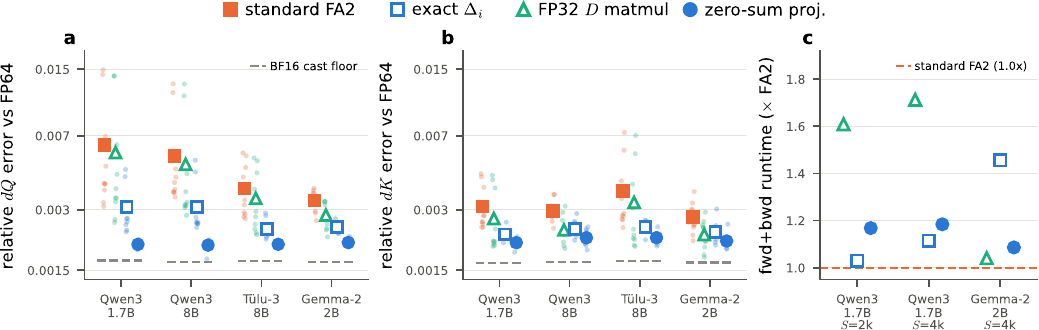}
    \caption{FlashAttention-2 backward modifications (dots: captured layers, markers: means). \textbf{(a, b)} Isolated attention-layer query ($dQ$) and key ($dK$) relative $\ell_2$ gradient error against $\FPsixtyfour$ reference across four pretrained architectures on captured sequences ($S \in [337, 787]$). \textbf{(c)} Isolated forward+backward kernel runtime relative to standard FlashAttention-2 at sequence lengths $S \in \{2\mathrm{k}, 4\mathrm{k}\}$ on an NVIDIA B200 GPU.}
    \label{fig:attention}
    \vspace{-0.5cm}
\end{figure}

We enforce zero-sum conservation in streamed tiles (\emph{zero-sum projection}) by evaluating
\begin{equation*}
    \tilde{D}'_{ij} = \tilde{D}_{ij} - \lambda_i \tilde{P}'_{ij}, \qquad \lambda_i = \frac{\rho_i}{m_i}, \qquad m_i = \sum_j \tilde{P}'_{ij},
\end{equation*}
with rounded weights $\tilde{P}'_{ij}$ casted from $\tilde{P}_{ij}$ and set $\lambda_i = 0$ when $m_i = 0$ \cite{chen2026broken} (with logit softcapping, $\tilde{P}'_{ij}$ and $\rho_i$ are weighted by the $\operatorname{sech}^2$ cap derivative). A second accumulator tile tracks $(\tilde{P}' K)_i$ during the $dQ$ loop and stores $\lambda \in \R^{B \times H \times S_q}$ for the $dK$ pass.
We compare it against two other implementations fixing the same issues in Figure~\ref{fig:attention}, promoted $D$ matmul~\cite{zhang2025sageattention3,zhang2026sagebwd} and exact $\Delta_i$~\cite{qiu2026why,ran2026turbopairformer}, along with the baseline FlashAttention-2.
In particlar, promoted $D$ matmul suppresses $\tilde{D}_{ij}$ rounding by splitting the score-gradient tile into three significand slices per $dQ$ and $dK$ matmul while keeping $\tilde{\Delta}_i$, while exact $\Delta_i$ removes the $\tilde{O}_i$ mismatch via a streamed pre-pass for $\Delta_i = \sum_k \tilde{P}_{ik} dP_{ik} / \sum_k \tilde{P}_{ik}$.

As shown in Figure~\ref{fig:attention}a,b, promoted $D$ matmul trims only the smaller $\tilde{D}_{ij}$ rounding error and exact $\Delta_i$ removes the dominant $\tilde{\Delta}_i$ mismatch. Since zero-sum projection cancels both the $\tilde{\Delta}_i$ bias and the row-sum component of $\tilde{D}_{ij}$ rounding, it brings $dQ$ and $dK$ errors closest to the output rounding floor on all four configs.
Runtime wise, zero-sum projection avoids extra HBM operations and score recomputation at the cost of two extra tile GEMMs, one $O(B H S_q)$ buffer, and higher register pressure, keeping backward overhead low across standard and softcapped attention (forward is unchanged). Promoted $D$ matmul adds four tensor-core tile GEMMs that slow Qwen3-1.7B while hiding behind $\tanh$ latency on Gemma-2-2B, whereas exact $\Delta_i$ adds an HBM sweep over $(K, V)$ that stays light on Qwen3-1.7B while paying a third $\tanh$-and-exponential pass under softcapping. As in Figure~\ref{fig:attention}c, zero-sum projection has moderate overhead on all three configs, while promoted $D$ matmul is faster on the softcapped attention models (Gemma-2-2B) while exact $\Delta_i$ is faster on the standard attention models (Qwen3-1.7B). Whether this layer level bias reduction translates into useful end-to-end training gains under lower precision forward passes are left for future work.

\section{Conclusions}\label{sec:discussion}

Output-loss rounding fixes alter and improve training outcomes if, and likely only if, Conditions~(C1)-(C4) hold simultaneously.
Standard pretraining, finetuning, distillation, and preference optimization pipelines usually violate Conditions~(C1)-(C3), leaving trajectories within hardware nondeterminism. Forced subset memorization on noisy or finite-sample data to satisfy condition (C1)-(C3) can also violate Condition~(C4), where removing the precision cliff degrades generalization.
Furthermore, in common mixed-precision pipelines, the gradient drift of current output-loss rounding error does not necessarily overcome noises of the other sources, such as the flash attention kernel, leading to negligible changes in most training configurations.

Beyond output-loss modifications, extending backward zero-sum conservation to FlashAttention-2 kernels could cancel both inner-product and score-gradient rounding biases in query and key gradients with low runtime, which could be a useful mechanism for low-precision training.
Evaluating these numerical mechanisms under sub-eight-bit, such as $\mathrm{FP8}$ and $\mathrm{FP4}$, projections and attention \cite{zhang2025sageattention3,zhang2026sagebwd} and in online reinforcement learning with mismatched rollout and trainer engines \cite{sheng2025hybridflow,qi2025defeating} could be a potential future direction of research.

\bibliography{bibliography}
\bibliographystyle{IEEEtranN}

\newpage
\appendix
\section{Analytical Bounds and Proofs}\label{app:theory}

\begin{proposition}[Hard-Target Cliff Threshold]\label{prop:app-cliff}
    Under $p$-bit round-to-nearest-even arithmetic with rounding operator $\operatorname{fl}(\cdot)$ \cite{ieee2019standard,higham2002accuracy}, let $z \in \R^V$ ($V \ge 2$) have target $y$ with $z_y > \max_{j \neq y} z_j$ and margin $m_y = z_y - \ln\sum_{j=1}^V (1 - \delta_{jy}) e^{z_j}$. Max-shifted evaluation forms $1 + S_y$ with $S_y = \sum_{j=1}^V (1 - \delta_{jy}) e^{z_j - z_y} = e^{-m_y}$. For exact $S_y$, $\operatorname{fl}(1 + S_y) = 1$ holds if and only if $S_y \le \frac{1}{2}\operatorname{ulp}(1) = 2^{-p}$, or $m_y \ge c_p := p\ln 2$, above which $\tilde{g}_y = 0$ while non-underflowing $\tilde{g}_{j \neq y} > 0$ give $\sum_{k=1}^V \tilde{g}_k > 0$.
\end{proposition}

\begin{proof}
    Unity has predecessor $1 - 2^{-p}$, successor $1 + 2^{-(p-1)}$ ($\operatorname{ulp}(1) = 2^{-(p-1)}$), and an even significand, so round-to-nearest-even maps $1 + s$ to $1$ if and only if $0 \le s \le 2^{-p}$ ($m_y \ge p\ln 2$). Above $c_p$, $\logsoftmax_y(z) = 0$ and $\tilde{g}_y = \operatorname{fl}(\exp(0) - 1) = 0$ while $e^{z_j - z_y} > 0$ until exponent underflow.
\end{proof}

\begin{proposition}[Minibatch Gradient Mass Loss Bound]\label{prop:app-dilution}
    Partition an $N$-token batch in a $p_{\mathrm{acc}}$-bit accumulator ($c_{\mathrm{acc}} = p_{\mathrm{acc}}\ln 2$) into collapsed tokens $\mathcal{C} = \{n : m_{n, y_n} \ge c_{\mathrm{acc}}\}$ ($\phi = |\mathcal{C}| / N$) and active tokens $\mathcal{A} = \{1,\dots,N\} \setminus \mathcal{C}$ with mean pull $\bar{g}_{\mathrm{soft}} := \frac{1}{|\mathcal{A}|}\sum_{n \in \mathcal{A}} |g_{n, y_n}| > 0$. Then
    \begin{equation*}
        \mu_{\mathrm{loss}} = \frac{\sum_{n \in \mathcal{C}} |g_{n, y_n}|}{\sum_{n=1}^N |g_{n, y_n}|} \le \frac{\phi \, 2^{-p_{\mathrm{acc}}}}{(1 - \phi)\bar{g}_{\mathrm{soft}} + \phi \, 2^{-p_{\mathrm{acc}}}} \le \frac{\phi}{1 - \phi}\frac{2^{-p_{\mathrm{acc}}}}{\bar{g}_{\mathrm{soft}}}.
    \end{equation*}

\end{proposition}

\begin{proof}
    Every $n \in \mathcal{C}$ satisfies $|g_{n, y_n}| = e^{-m_{n, y_n}} / (1 + e^{-m_{n, y_n}}) \le 2^{-p_{\mathrm{acc}}}$, so $\sum_{n \in \mathcal{C}} |g_{n, y_n}| \le \phi N 2^{-p_{\mathrm{acc}}}$. Monotonicity of $x \mapsto x / (a + x)$ on $x \ge 0$ for $a = (1 - \phi)N\bar{g}_{\mathrm{soft}} > 0$ yields both bounds.
\end{proof}

\begin{proposition}[Fisher Nullspace Drift Under Adaptive Preconditioning]\label{prop:app-soft-optim}
    Let $\theta^* \in \R^{P_\theta}$ satisfy $z_S(x_n, \theta^*) = z_T(x_n)$ ($p_n = \softmax(z_T(x_n))$) across $N$ training inputs with Jacobians $J_n = \partial z_S(x_n, \theta)/\partial\theta|_{\theta^*}$ and training Fisher $F_{\mathrm{train}} = \frac{1}{N}\sum_{n=1}^N J_n^\top (\operatorname{diag}(p_n) - p_n p_n^\top) J_n$ (held-out Fisher $F_{\mathrm{val}}$). Under a persistent rounding bias $b = b_\parallel + b_\perp$ ($b_\perp \in \ker(F_{\mathrm{train}})$), SGD arrests on $\operatorname{range}(F_{\mathrm{train}})$ at $-F_{\mathrm{train}}^+ b_\parallel$ with $O(\eta \|b_\perp\|)$ nullspace steps, whereas Adam ($D_t = \operatorname{diag}(\sqrt{\hat{v}_t} + \epsilon)$) takes $O(\eta)$ steps along $\ker(F_{\mathrm{train}})$ on coordinates with $|b_i| \gg \epsilon$, inflating $\frac{1}{2}\Delta\theta^\top F_{\mathrm{val}} \Delta\theta$ whenever $\Delta\theta$ has nonzero $F_{\mathrm{val}}$-norm.
\end{proposition}

\begin{proof}
    Second-order expansion around $\theta^*$ gives $\nabla_\theta L_{\mathrm{train}}(\theta^* + \Delta\theta) = F_{\mathrm{train}}\Delta\theta + O(\|\Delta\theta\|^2)$. Curvature on $\operatorname{range}(F_{\mathrm{train}})$ balances $b$ where $F_{\mathrm{train}}\Delta\theta + b \in \ker(F_{\mathrm{train}})$, while $\ker(F_{\mathrm{train}})$ has zero restoring force and accumulates linear drift rescaled by $(|b_i| + \epsilon)^{-1} \approx |b_i|^{-1}$ for $|b_i| \gg \epsilon$.
\end{proof}

\clearpage
\section{Experimental Configurations}\label{app:setup}

Table~\ref{tab:app-setup} lists the architectures, optimizer hyperparameters, and evaluation horizons for Sections~\ref{sec:mechanisms}-\ref{sec:attention}.

\begin{table}[!ht]
    \centering
    \caption{Experimental architectures, optimizer hyperparameters, and evaluation horizons across Sections~\ref{sec:mechanisms}-\ref{sec:attention}.}
    \label{tab:app-setup}
    \footnotesize
    \setlength{\tabcolsep}{6pt}
    \renewcommand{\arraystretch}{1.14}
    \begin{tabular}{@{}ll@{}}
        \toprule
        \multicolumn{2}{@{}l@{}}{\textbf{MNIST Hard-Target Classification} (Figure~\ref{fig:c2-masking}a) \cite{lecun1998gradient}}                                                                                                   \\
        \quad Architecture       & \parbox[t]{11.0cm}{\raggedright $1.20\text{M}$ ConvNet ($32, 64$ $3\times 3$ conv, $2\times 2$ max-pool, dropout $0.25, 0.5$, linear $9216\to 128\to 10$)}                                         \\
        \quad Optimizer          & \parbox[t]{11.0cm}{\raggedright Adam ($\mathrm{lr}=10^{-3}$, $\epsilon=10^{-8}$, decoupled weight decay $\lambda \in \{0, 1\}$)}                                                                   \\
        \quad Data \& horizon    & \parbox[t]{11.0cm}{\raggedright $n \in \{60{,}000, 256\}$ images, batch size $64$, $5$-$20$ paired seeds}                                                                                          \\
        \midrule
        \multicolumn{2}{@{}l@{}}{\textbf{Synthetic Soft-Target Distillation} (Figure~\ref{fig:c2-masking}b)}                                                                                                                          \\
        \quad Architecture       & \parbox[t]{11.0cm}{\raggedright $156$-parameter $2$-layer $\tanh$ MLP ($7 \to 12 \to 5$), distillation temperature $T = 4$}                                                                        \\
        \quad Optimizer          & \parbox[t]{11.0cm}{\raggedright Adam ($\mathrm{lr}=10^{-2}$, $\epsilon=10^{-8}$) or SGD ($\mathrm{lr}=0.1$)}                                                                                       \\
        \quad Data \& horizon    & \parbox[t]{11.0cm}{\raggedright $N = 16$ reused or fresh Gaussian inputs, $16{,}384$ held-out eval inputs, $5$ seeds}                                                                              \\
        \midrule
        \multicolumn{2}{@{}l@{}}{\textbf{Modular-Addition Grokking: Transformer \& MLP} (Figure~\ref{fig:grok-scope}) \cite{nanda2023progress,prieto2025grokking}}                                                                    \\
        \quad Transformer        & \parbox[t]{11.0cm}{\raggedright $1$ layer, width $128$, $4$ heads, MLP $512$, AdamW ($\mathrm{lr}=10^{-3}, \beta=(0.9, 0.98), \epsilon \in \{10^{-8}, 10^{-12}\}, \lambda \in \{0.1, 1\}$)}        \\
        \quad ReLU MLP           & \parbox[t]{11.0cm}{\raggedright $3$ layers, width $200$, AdamW ($\mathrm{lr}=5\times 10^{-4}, \beta=(0.9, 0.99), \epsilon=10^{-25}, \lambda=0$)}                                                   \\
        \quad Data \& horizon    & \parbox[t]{11.0cm}{\raggedright $a + b \bmod 113$ ($f \in \{0.6, 0.7\}$), $20\mathrm{k}$-$100\mathrm{k}$ steps, $12$ seeds per arm}                                                                \\
        \midrule
        \multicolumn{2}{@{}l@{}}{\textbf{Single-Step Checkpoints, $T=1$ Distillation \& DPO} (Figures~\ref{fig:llm-val}, \ref{fig:llm-e2e}d) \cite{yang2025qwen3,gemmateam2024gemma,lambert2024tulu}}                                 \\
        \quad Checkpoints        & \parbox[t]{11.0cm}{\raggedright Qwen3-1.7B/8B-Base, Gemma-2-2B-it, Llama-3.1-Tulu-3-8B-SFT/DPO}                                                                                                    \\
        \quad Optimizer \& DPO   & \parbox[t]{11.0cm}{\raggedright AdamW ($\mathrm{lr} \in \{5\times 10^{-6}, 10^{-5}\}, \beta=(0.9, 0.999), \epsilon=10^{-8}$), $\beta_{\mathrm{DPO}} = 5$ (\texttt{norm}) and $0.1$ (\texttt{sum})} \\
        \quad Batches \& warmup  & \parbox[t]{11.0cm}{\raggedright Response-masked ($\le 1{,}024$ tokens: $16$ GSM8K or $8$ T\"ulu-3 seqs), $30$-$50$ warmup steps ($100$ on Qwen3 mem.)}                                             \\
        \midrule
        \multicolumn{2}{@{}l@{}}{\textbf{Two-Hop Knowledge-Composition Grokking} (Figure~\ref{fig:llm-e2e}a) \cite{wang2024grokked}}                                                                                                  \\
        \quad Architecture       & \parbox[t]{11.0cm}{\raggedright $97.8\text{M}$-parameter $8$-layer GPT-2 under $\FPsixteen$ automatic mixed precision}                                                                             \\
        \quad Optimizer          & \parbox[t]{11.0cm}{\raggedright AdamW ($\mathrm{lr}=10^{-4}$ after $2{,}000$-step warmup, $\epsilon=10^{-8}$, weight decay $0.1$, global-norm clip $1.0$)}                                         \\
        \quad Data \& horizon    & \parbox[t]{11.0cm}{\raggedright Synthetic relation chains $(e_1, r_1, r_2) \to (e_3, \texttt{</a>})$, batch size $512$, $300\mathrm{k}$ steps}                                                     \\
        \midrule
        \multicolumn{2}{@{}l@{}}{\textbf{GSM8K Supervised Finetuning \& Subset Memorization} (Figure~\ref{fig:llm-e2e}b, c) \cite{cobbe2021training,sheng2025hybridflow}}                                                             \\
        \quad Checkpoint         & \parbox[t]{11.0cm}{\raggedright Qwen3-1.7B-Base, evaluated in $\FPthirtytwo$ on all $1{,}319$ GSM8K test problems}                                                                                 \\
        \quad Optimizer          & \parbox[t]{11.0cm}{\raggedright AdamW ($\mathrm{lr}=2\times 10^{-5}$, $\beta=(0.9, 0.95)$, $\epsilon=10^{-8}$, $\lambda=0.01$, global-norm clip $1.0$)}                                            \\
        \quad Regimes            & \parbox[t]{11.0cm}{\raggedright $7{,}473$ problems ($2$ epochs, batch $32$, $5$ paired seeds) or $256$-problem subset ($60$ epochs, batch $16$, $4$ seeds)}                                        \\
        \midrule
        \multicolumn{2}{@{}l@{}}{\textbf{Streamed Tiled-Attention Kernel Benchmarks} (Figure~\ref{fig:attention})}                                                                                                                    \\
        \quad Models             & \parbox[t]{11.0cm}{\raggedright Triton FlashAttention-2 backward arms on Qwen3-1.7B, Qwen3-8B, T\"ulu-3-8B-SFT, Gemma-2-2B}                                                                        \\
        \quad Accuracy \& timing & \parbox[t]{11.0cm}{\raggedright $10$ captured layer activations/model ($S \in [337, 787]$), $8 \times 3$ interleaved CUDA-event calls ($S \in \{2\mathrm{k}, 4\mathrm{k}\}$)}                      \\
        \bottomrule
    \end{tabular}
\end{table}
\FloatBarrier\mbox{}

\end{document}